\def\arxivversion{}
\documentclass{article}
\usepackage{iclr2027_conference,times}
\ifdefined\arxivversion\iclrfinalcopy\fi

\usepackage{amsmath,amsfonts,bm}

\def\eqref#1{equation~\ref{#1}}

\def\1{\bm{1}}

\DeclareMathAlphabet{\mathsfit}{\encodingdefault}{\sfdefault}{m}{sl}
\SetMathAlphabet{\mathsfit}{bold}{\encodingdefault}{\sfdefault}{bx}{n}

\usepackage{hyperref}
\usepackage{url}
\usepackage{booktabs}
\usepackage{multirow}
\usepackage{array}
\usepackage{longtable}
\usepackage{graphicx}
\usepackage{xcolor}
\usepackage{tikz}
\usetikzlibrary{positioning,arrows.meta,calc,shadows,patterns}
\usepackage{fontawesome5}
\definecolor{bmfill}{HTML}{CCE3FD}\definecolor{bmline}{HTML}{257DE0}
\definecolor{dsfill}{HTML}{EFEFEF}\definecolor{dsline}{HTML}{666666}
\definecolor{rootfill}{HTML}{1757AC}\definecolor{lmmark}{HTML}{F47230}
\definecolor{inkprimary}{HTML}{191919}\definecolor{inksecondary}{HTML}{666666}

\title{A Codebook for Benchmark Lineage:\\Coding What Changes When a Benchmark Is Built from Another}

\ifdefined\arxivversion
\author{Xinyi Liu$^{1}$\quad Ziqin Xu$^{2}$\quad Jiaguo Feng$^{2}$\quad David A. Smith$^{1}$\\
$^{1}$Khoury College of Computer Sciences, Northeastern University, Boston, MA, USA\\
\texttt{liu.xinyi10@northeastern.edu}, \texttt{dasmith@ccs.neu.edu}\\
$^{2}$Huazhong University of Science and Technology, Wuhan, China\\
\texttt{u202511603@hust.edu.cn}, \texttt{u202511074@hust.edu.cn}}
\else
\author{Anonymous authors\\Paper under double-blind review}
\fi

\begin{document}
\maketitle
\ifdefined\arxivversion\lhead{Preprint}\fi

\begin{abstract}
New benchmarks are often built from older ones. Their items are selected,
translated, reformatted or relabelled, increasingly with the help of
language models. Existing documentation frameworks mainly describe where a
benchmark's data came from and under what licence. We present a codebook
that records what each derivation step changed about the evaluation. Each step is an edge between two nodes. The
two ends are compared on 16 dimensions grouped into research scope, input,
output, task and evaluation. The target construct is compared
as one of seven relations, such as narrower or broader. The edge records
the source split, 11 derivation operations, whether the meaning of the
input changed, and which construction steps used a language model. Twelve
of the 16 dimensions were admitted with a published derivation that changed
them while neighbouring dimensions stayed fixed. We describe how the codebook was built,
including a log of 50 rules for hard cases. We then apply it to 48
benchmarks with 1,422 edges. The coded fields can locate test items drawn
from an upstream training or development split and show which derivations
changed what a benchmark measures. Language-model agents drafted the codes,
and humans reviewed them in 51,615 judgements, of which 94.4\% marked the
coded field correct. We also report
signs of automation bias in review and an independent double coding of 110
edges. Mean Brennan--Prediger $\kappa$ was 0.88 between the two annotators,
and 0.81 and 0.82 between each annotator and the reviewed codes.
\end{abstract}

\section{Introduction}

A benchmark score is usually read as a property of the model. But the items
behind it have a history, which we call the benchmark's lineage. MMLU-Pro filters MMLU and expands its answer
options from four to ten \citep{wang2024mmlupro}. MGSM translates a sample
of GSM8K into ten languages \citep{shi2023mgsm}. MINT turns static problems
into multi-turn tool use \citep{wang2024mint}. Each step can change what
the score measures, and each step can carry an upstream defect, such as a
label error, into the new benchmark.

Three lines of work are close to this history, and each answers a different
question. Documentation
frameworks such as datasheets \citep{gebru2021datasheets} and provenance
audits \citep{longpre2024dpi} record a dataset's origin, composition and
licence. Studies of dataset reuse trace how datasets are reused and which
descend from which \citep{koch2021reduced,peng2021mitigating,rahman2025hugginggraph,li2026tracing}.
These studies work at the level of whole datasets. Benchmark taxonomies describe one benchmark
at a time, on axes such as task, domain and language
\citep{liang2023helm,wang2022supernatural}, or classify generalisation
experiments by the kind of shift they test \citep{hupkes2023taxonomy}.
Construct-validity work codes what a benchmark claims to measure and how
\citep{bean2025measuring}. As far as we found, none of them compares what a
benchmark evaluates with what its parent evaluated, so none records, for a
given derivation step, whether the input language changed, whether the answer space changed, whether
test items came from an upstream training split, or whether the new
benchmark still measures what its parent did.

\begin{figure}[t]
\centering
\resizebox{\linewidth}{!}{\input{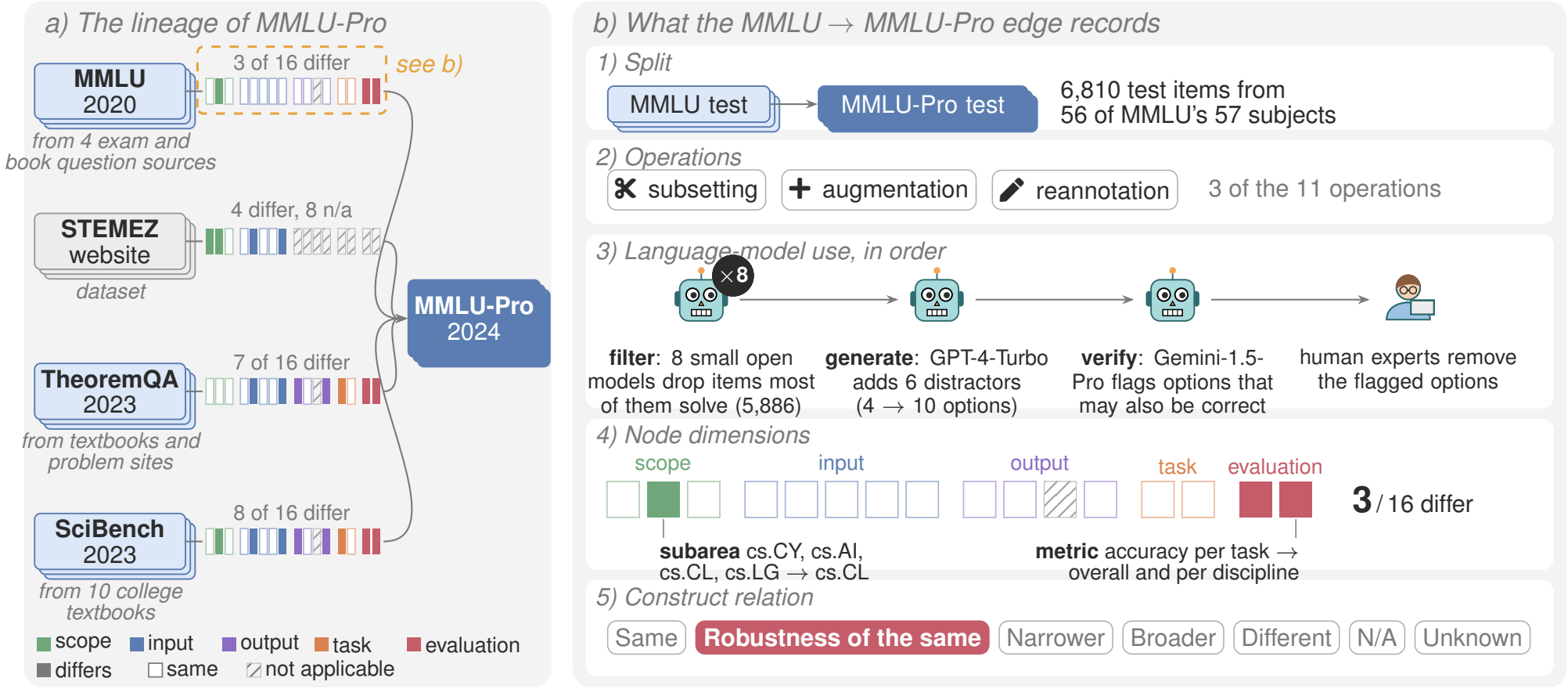}}
\caption{What the codebook records, shown for MMLU-Pro from the coded data.
(a) Each arrow is one coded edge. Its barcode shows which of the 16 node
dimensions differ between the two ends, coloured by group as in
Table~\ref{tab:dims}. The construct cell counts any relation other than
\emph{same}. STEMEZ is a website, so the dimensions defined only between
benchmarks do not apply. (b) The MMLU edge in full. It shows the split
mapping, the derivation operations, each step that used a language model,
marked with a robot, and the human step the record names. It also shows the
dimensions that differ and the construct relation, which is one of seven.
The codebook codes four options becoming ten as robustness of the same and
leaves the answer space unchanged (\S\ref{sec:codebook}).}
\label{fig:example}
\end{figure}

We present a codebook that records these changes for each derivation step,
together with evidence on how reliably it can be applied. We make
three contributions.
\begin{enumerate}
\item \textbf{A codebook for benchmark lineage} (\S\ref{sec:codebook}). The
unit is a derivation edge between two nodes. Nodes are compared on 16
dimensions in five groups. Edges record the split mapping, 11 derivation
operations, semantic change and language-model involvement. The target
construct is compared as one of seven relations, following measurement
theory \citep{jacobs2021measurement}.
\item \textbf{A documented development process} (\S\ref{sec:development} and
Appendix~\ref{app:dev}).
It covers an admission criterion for dimensions, the dimensions removed and
why, and a log of comparison rules that stopped growing before coding ended.
\item \textbf{Coded data and reliability evidence}
(\S\ref{sec:application}--\ref{sec:reliability}). We code 48 benchmarks
with 1,422 edges and report 51,615 human review judgements. We show how
often reviewers corrected each part of the codebook, signs of automation
bias, and an independent double coding.
\end{enumerate}
The codebook, the coding guide and
the coded data will be made publicly available. Figure~\ref{fig:example} shows what the codebook records
for one familiar benchmark.

\section{The Codebook}
\label{sec:codebook}

\paragraph{Unit of analysis.} A \emph{node} is a dataset or a benchmark,
scoped to the smallest complete unit that was inherited, such as one task
or one language branch. It counts as a benchmark only if its paper defines
a prediction task, designates test items, gives a scoring rule and reports
model results. An \emph{item} is one example in a node. An \emph{edge}
links a parent to a child when the child uses concrete content of the
parent, such as items, labels, templates or environment assets. Tools,
metrics and ideas do not create edges. Tracing starts from each task a
benchmark reports scores on, its root task, and stops at the first dataset
unless that dataset contains content from a benchmark. The nodes and edges
traced from one benchmark form its \emph{lineage}.

\paragraph{Node dimensions.} Each node is described on 16 dimensions, and
each edge records both endpoints' values and whether they differ
(Table~\ref{tab:dims}). The five groups each answer one question about what
a score on that node means. \emph{Research scope} records the field a study
belongs to and keeps it apart from what the data are about, since an NLP
benchmark can contain medical questions. Subareas are coded as arXiv
categories.\footnote{\url{https://arxiv.org/category_taxonomy}} \emph{Input} records what the model actually
sees, \emph{output} what it must produce, \emph{task} what it must do and
whether it acts in one turn or several, and \emph{evaluation} what is
claimed to be measured and how it is scored. Several pairs are kept apart on
purpose. Content type records what information the input carries, and
modality records which medium carries it. Prediction target records what is
predicted, and answer space records which answers are allowed. Turning
three-way NLI into a binary task changes the answer space and leaves the
target unchanged. Task operation is kept apart from the target construct
because the same entailment labels can test lexical inference or negation.
Several dimensions have direct precedents. Domain and language are scenario
axes in HELM \citep{liang2023helm}, and Super-NaturalInstructions records
input and output language separately for every task
\citep{wang2022supernatural}. Appendix~\ref{app:basis} gives the basis for
each dimension.

\paragraph{Target construct as a relation.} What authors say they measure
need not be what their items measure \citep{jacobs2021measurement,bean2025measuring}.
We therefore record each side's stated construct and code the edge by what
the inherited items can actually test. The seven values are \emph{same}, \emph{narrower}, \emph{broader},
\emph{robustness of the same}, \emph{different}, \emph{not applicable} and
\emph{unknown}. A child is narrower when it keeps part of the parent's
construct or drops one of its diagnostic designs. Robustness of the same
means the same ability under a controlled variation, such as more answer
options. Different means that neither construct contains the other. A
changed metric, prompt or answer format does not by itself make a new
construct. The construct-validity studies we reviewed focus on individual
benchmarks. Our codebook represents construct change as a relation between
a parent and its child. This relation also has the lowest agreement of the
single-valued fields (\S\ref{sec:reliability}).

\paragraph{Edge fields.} The split mapping records which parent split the
items came from and which child split they enter, so that child test items
drawn from upstream training or development data can be found. The
operations field takes one or more of 11 operations, namely direct reuse,
subsetting, reformulation, translation, information extraction, new
annotation, reannotation, label remapping, joint instance integration,
augmentation and modality extraction. The semantic-change field records
whether the meaning of the full task input changed, and inherited label
errors are noted there too. Language-model involvement is recorded separately
for generation, rewriting, filtering, annotation, verification and
simulation. Models that were only evaluated do not count.
Each edge also keeps a matched example from each side and an evidence level,
which is candidate, evidence-supported, row-verified or human-verified.
Both studies' research questions, the child's
evaluation contexts and the evaluated models are also kept, so that a
published comparison can be located and re-run. Appendix~\ref{app:fields}
lists all 18 coded edge fields.

\paragraph{Comparison rules.} Fifty comparison rules settle recurring hard cases,
most with an example. When a child is assembled from several sources and
each item comes from one source, the input dimensions describe only the part
this source contributed. When items fuse several sources, each source is
compared with the whole child. Dropping the image from an image--caption
pair changes content type and modality. Taking only the English version of
a multilingual dataset does not change the language, because the parent
node is that English version alone. When the published data disagree
with the paper, the data win and the paper's claim goes into the comments.
Rules also fix granularity. Adding options leaves the type of answer space
unchanged, because each item still takes one lettered option as its answer.
MMLU-Pro's expansion from four to ten options is therefore coded as
augmentation and as robustness of the same construct. The number and presentation of options do affect scores
\citep{wang2024mmlupro,zheng2024mcq}, and the construct relation is where
the codebook records that.

\begin{table}[t]
\centering\scriptsize
\setlength{\tabcolsep}{3pt}
\begin{tabular}{@{}p{0.17\linewidth}p{0.36\linewidth}p{0.33\linewidth}r@{}}
\toprule
Dimension & Question coded for each node & Example of a change & Changed \\
\midrule
\multicolumn{4}{@{}l}{\emph{Research scope}} \\
Research area & Which discipline is the study in? & Strange Stories test $\rightarrow$ ToMBench, psychology $\rightarrow$ CS & 32.4\%$^{b}$ \\
Subarea & Which subfield, as arXiv categories? & cs.CL $\rightarrow$ cs.CL + cs.AI & 80.2\%$^{a}$ \\
Domain & What are the data about? & HolisticBias $\rightarrow$ Cross-Care, identity terms $\rightarrow$ medicine & 10.2\%$^{c}$ \\
\multicolumn{4}{@{}l}{\emph{Input}} \\
Content type & What information does the input carry? & image + caption $\rightarrow$ caption & 29.8\% \\
Linguistic form & How is the text expressed in its language? & SuperGLUE $\rightarrow$ FunGLUE \citep{gupta2023biphone} & 54.5\% \\
Language & Which natural languages? & GSM8K $\rightarrow$ MGSM \citep{shi2023mgsm} & 10.7\% \\
Modality & Which media carry the input? & Flickr30k $\rightarrow$ SNLI & 17.5\% \\
Input schema & Which fields does the model receive? & NQ $\rightarrow$ NQ-Open \citep{lee2019latent} & 65.0\% \\
\multicolumn{4}{@{}l}{\emph{Output}} \\
Prediction target & What must be predicted? & SNLI $\rightarrow$ e-SNLI \citep{camburu2018esnli} & 50.2\% \\
Output modality & In which medium is the answer? & MS COCO $\rightarrow$ MMBench, boxes $\rightarrow$ option letter & 12.0\%$^{e}$ \\
Output language & In which language is the answer? & SQuAD $\rightarrow$ SQuAD-it, English $\rightarrow$ Italian & 62.9\%$^{d}$ \\
Answer space & Which answers are allowed? & Breaking NLI $\rightarrow$ CURRICULUM, 3 $\rightarrow$ 2 labels \citep{chen2022curriculum} & 58.8\% \\
\multicolumn{4}{@{}l}{\emph{Task}} \\
Task operation & What must the model do? & XOR-TyDi QA $\rightarrow$ IndicGenBench, extract $\rightarrow$ generate & 48.9\%$^{f}$ \\
Interaction structure & One turn, several turns, tool use? & GSM8K $\rightarrow$ MINT \citep{wang2024mint} & 3.2\% \\
\multicolumn{4}{@{}l}{\emph{Evaluation}} \\
Target construct & What is claimed to be measured, as a relation? & MultiNLI $\rightarrow$ XNLI, matched/mismatched design dropped, narrower & 76.5\% \\
Metric & How are outputs scored? & SQuAD 1.1 $\rightarrow$ 2.0 \citep{rajpurkar2018know} & 78.1\%$^{g}$ \\
\bottomrule
\end{tabular}
\caption{The 16 node dimensions. ``Changed'' is the share of the 1,090 own edges (\S\ref{sec:application}),
among those where the dimension applies to both endpoints, on
which the two endpoints differ. For the target construct it counts any
relation other than \emph{same}. Output and task dimensions apply only
between benchmarks, which leaves 616 edges. $^{a}$Inflated by a late rule
that compares arXiv category sets, so adding one category counts as a
change. $^{b}$Of the 353 changes, 284 start from a source that is not a research asset, such as Wikipedia or an exam website. Between two research assets the rate is 6.3\%, and every such change has computer science in the target's field. $^{c}$The rate across top-level topic categories is 7.2\%. The rest are changes of subtopic within one category. $^{d}$Of the 127 changes, 110 are between a natural-language answer and a label, letter or number, which the codebook records as having no language. Between two natural-language answers the rate is 18.2\%, or 16 of 88. $^{e}$Of the 74 changes, 19 are between two text answers, such as class label $\rightarrow$ option letter, and are closer to answer-space changes. Of the other 55, 41 add or drop boxes or masks. $^{f}$Of the 301 changes, 28 keep the operation category and differ only in detail, for example when an optional explanation is dropped. $^{g}$Of the 481 changes, 110 keep the same metric families and change only the scoring rule, for example by dropping circular evaluation of options. Another 150 add or drop a metric family, 179 switch to a disjoint set, and 42 overlap partly.}
\label{tab:dims}
\end{table}

\section{How the Codebook Was Built}
\label{sec:development}
We follow the taxonomy-development method of \citet{nickerson2013method}.
The meta-characteristic is what a derivation step changes about the
evaluation, and every dimension follows from it. A pilot on five benchmarks
first checked that annotators could tell a child that reuses a parent's data
from one that only cites it. We then sought, for each dimension, a published
derivation that changes it while neighbouring dimensions stay fixed, which is a
case-based form of the requirement that dimensions be distinct
\citep{nickerson2013method}. Table~\ref{tab:dims} and
Appendix~\ref{app:basis} give these cases. Three candidates
failed. Response format is already covered by the answer space, prompting
protocol is a setting of the run while the codebook records the data, and scoring target
could not be coded apart from the metric. Output modality was kept without
such a case. Three research-scope dimensions were added later so that
lineages could be compared across fields. The 50 comparison rules grew in
dated batches during coding, and none was added in the final week before the
data were sealed, which meets the method's ending condition.
Appendix~\ref{app:dev} gives the full history.

\section{Application to 48 Benchmarks}
\label{sec:application}

\paragraph{Corpus.} Root benchmarks come from the 445 LLM benchmarks whose
papers \citet{bean2025measuring} coded. Their coding records where each
benchmark's items come from. We kept all 34 benchmarks whose items they
code as built only from other benchmarks. Another 160 are built partly from
other benchmarks. We chose 14 of these by hand to cover medicine, psychology
and agents, 8, 2 and 4 benchmarks respectively. This part of the corpus is a
purposive sample. The 48 benchmarks span QA, reasoning, multilinguality, code,
vision--language and clinical NLP. The sealed data contain 299 root tasks, 1,049 nodes and 1,422
edges. Of these, 1,090 are own edges, each coded in one lineage. The other
332 repeat an own edge in further lineages that share the same step, and
percentages leave them out. This selection weights the corpus toward
benchmarks with a derivation history. Its change rates describe these lineages and may not
hold for benchmarks in general.

\paragraph{Coding procedure.} Language-model agents drafted each lineage in
two stages. The tracing stage found nodes, edges and evidence, and a human
checked the draft structure before coding began. The coding stage filled
both tables under the codebook and a registry that forces a node to keep
the same values wherever it appears. Scripts validated vocabularies,
structure and cross-lineage consistency. Edges were matched row by row
against the public files where possible, mostly by the agent pipeline. Of
the own edges, 34.2\% are row-verified and 65.5\% are supported by papers,
documentation or partial matches. These evidence levels record how an edge
was matched to data. Whether it was reviewed is recorded separately
(\S\ref{sec:reliability}).

\paragraph{What the coded data look like.} Every dimension changes on at
least 20 own edges (Table~\ref{tab:dims}), so none is idle
\citep{nickerson2013method}. Apart from subarea, whose rate is inflated by a
late rule, the dimensions that change most often are the metric at 78.1\%,
the target construct at 76.5\% and the input schema at 65.0\%. Interaction
structure changes least, on 3.2\% of edges or 20 edges. Of the comparable
edges, 40.1\% are
coded as a different construct, 16.9\% narrower, 16.9\% broader and 2.6\%
robustness of the same. Among operations, subsetting occurs on 81.7\% of
edges, new annotation on 43.3\% and reformulation on 42.0\%, while direct
reuse with no other operation accounts for 3.8\%. The meaning of the input
changes on 62.8\% of edges, and a language model took part in construction
on 31.7\%.
In a count made after the data were sealed, input dimensions often change
together. Of 191 modality changes, 188 also change content type, and 93\% of
content-type and 89\% of linguistic-form changes come with an input-schema
change. Language is the most separable input dimension. Of its 103 changes,
46 leave the other input dimensions unchanged. The admission cases show
that dimensions can change on their own. In the coded data, derivations usually restructure
the input as a whole. Output dimensions are tied more closely still. Of 309
prediction-target changes, 297 also change the answer space, and so do all
55 changes of output modality across value categories. So do 280 of the 301
task-operation changes. No change of interaction structure occurs alone. Of
the 20, 16 also change the operation, 11 of them because a rule added during
coding reserves the agent-actions operation for tool and environment tasks.

\begin{figure}[t]
\centering
\includegraphics[width=\linewidth]{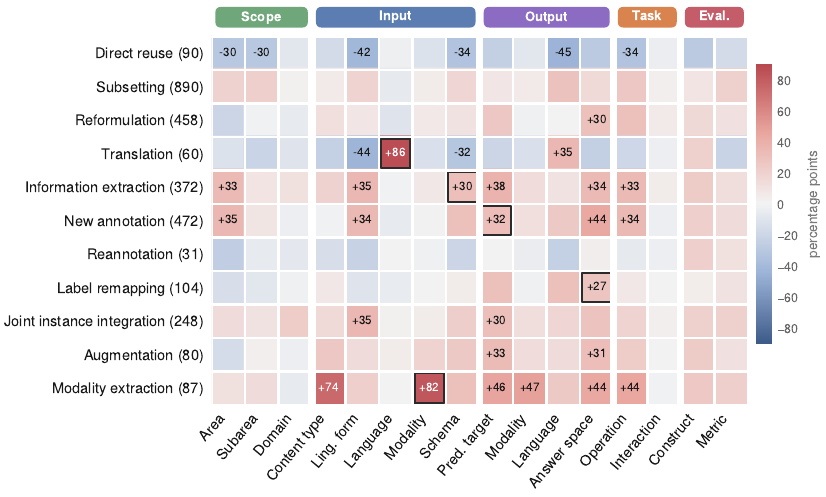}
\caption{Change, in percentage points, in how often each node dimension
differs between the two ends of an edge when an operation is present,
relative to edges without it. Red means more change and blue means less.
Row labels give the number of edges with the operation. Output, task and
evaluation dimensions apply only between benchmarks. Values are printed
where the difference is at least 30 points and for the outlined pairs, which
the operation definitions imply. Computed on the 1,090 own
edges.}
\label{fig:opdim}
\end{figure}

\paragraph{Do the fields behave as defined?} If the operations and the node
dimensions record what their definitions say, edges with an operation should
change the dimensions it is defined to touch more often.
Figure~\ref{fig:opdim} compares, for each operation, how often each
dimension changes on edges with the operation and on edges without it. The
clearest pairs follow directly from the definitions. Edges with translation
change the input language on 91.5\%, against 5.4\% without it, a difference
of $+86$ points, and edges with modality extraction change modality on
93.1\%, against 11.0\%, or $+82$. Label remapping and answer space at $+27$, new annotation and
prediction target at $+32$, and information extraction and input schema at
$+30$ also move in the expected direction. Edges with translation change linguistic form less often, on
13.3\% against 57.0\%. This is expected, because linguistic form is defined by kind of
text, such as questions, declarative sentences or dialogue, and a change of
language is coded under Language. Edges with direct reuse change less often on all 16
dimensions. Interaction structure moves with no operation, and every
difference stays within $\pm6$ points. The operation list therefore does
not capture that change, and it must be coded separately. The construct
relation tracks the other dimensions in the same
way. Only 23 of the 247 edges coded \emph{different} leave every output and
task dimension unchanged, while 105 of the 145 coded \emph{same} do.
We marked the expected pairs from the definitions, but after seeing the
data. This is therefore an internal consistency check. It was not
pre-registered.

\section{Reliability Evidence}
\label{sec:reliability}

\paragraph{Human review.} Every benchmark's lineage was reviewed by a human
reviewer. Two reviewers and a group of students made 51,615 judgements on
coded fields, and 94.4\% marked the field correct. The 16 categorical
dimensions were the most stable, with 4.7\% of node values and 4.0\% of edge
comparisons not judged correct. How the evaluated models were adapted was
hardest, at 29.0\%. Appendix~\ref{app:review} breaks the verdicts down by
part of the codebook and reports objections, agreement between reviewers and
signs of automation bias.

\paragraph{Independent double coding.} Two annotators independently
re-coded a stratified random sample of 110 edges, 10.1\% of the own edges,
from the papers alone and without the reviewed codes or AI assistants. They
coded whether the edge holds, train/dev-to-test reuse, the 11 operations,
semantic change, language-model involvement and the target-construct
relation. Over 21 items, mean Brennan--Prediger $\kappa$ was 0.88 between
the annotators, with 93.3\% agreement, and 0.81 and 0.82 between each
annotator and the reviewed codes. Agreement was lowest for the reformulation
operation, at 0.60 between the annotators, and among single-valued fields
for the target-construct relation, at 0.78. Agreement on complete operation
sets was lower. The two annotators gave identical sets for 54.3\% of the
105 edges both coded as holding, with a mean Jaccard similarity of 0.80.
Exact agreement with the reviewed sets was 35.2\% and 30.0\% for the two
annotators, over 105 and 110 edges.
Where both annotators departed
from the reviewed codes, they more often added an operation than removed
one, and adjudication upheld 42 of the 53 operations they both added.
Appendix~\ref{app:irr} gives the protocol, per-field results and the
adjudication.

\section{What the Codebook Enables}
\label{sec:enables}

Because each code is tied to an edge and a field, the coded lineages can
be counted and queried. The split mapping finds test items drawn from an
upstream training or development split. The comments record where a paper
or its documentation disagrees with the released data. Language-model
involvement shows which construction steps used a model, and which model.
The construct relation, read with the node dimensions, shows which
derivations changed what is measured and in what direction. Because the
research questions, evaluation contexts and evaluated models are kept, a
published comparison can be located and re-run on the items it actually
used. Datasheets and citation graphs were not designed to record these
fields. Each question needs a field that says which split the items came from,
what was done to them, or which model was involved.

\section{Limitations}

The codebook was built and applied by the same team, on 48 benchmarks that
are mostly English and text-centred. We have not tested whether outside
annotators can apply it from the documentation alone. Coding was drafted by
language-model agents, and human verdicts on AI drafts are not independent
of the drafts (Appendix~\ref{app:review}). The corpus is weighted toward
benchmarks with a derivation history, and the two double-coding annotators
had reviewed some of the drafted codes beforehand. Four dimensions have no
admission case, and the criterion does not show that the set is complete. Some change rates depend on rule choices, as the
subarea row shows.

\ifdefined\arxivversion
\subsubsection*{Acknowledgments}
We thank the students who reviewed node codes as part of a course
assignment.
\fi

\bibliography{references}
\bibliographystyle{iclr2027_conference}

\appendix

\section{LLM Usage}
Language-model agents drafted the lineage traces and codes. The agents were
Claude Opus and Sonnet, with GPT through Codex for a few benchmarks. They
also proposed resolutions for reviewer objections, which a human decided,
and ran spot checks of reviewed fields. The double coding in \S\ref{sec:reliability} was
done without AI assistants. A language model helped draft and edit this
paper. All numbers were checked against the analysis files.

\section{Basis for Each Dimension}
\label{app:basis}

{\scriptsize
\setlength{\tabcolsep}{3pt}\renewcommand{\arraystretch}{1.1}
\begin{longtable}{@{}>{\raggedright\arraybackslash}p{0.15\linewidth}p{0.50\linewidth}p{0.32\linewidth}@{}}
\caption{Basis for each dimension. Prior definitions come from the pilot
specification and from sources added while writing. Witness derivations are
the admission cases of \S\ref{sec:development}. They come from the pilot
except those marked $^\dagger$, which are taken from the coded data.}\\
\toprule
Dimension & Prior definition or use, and boundary & Witness derivation \\
\midrule
\endfirsthead
\toprule
Dimension & Prior definition or use, and boundary & Witness derivation \\
\midrule
\endhead
\bottomrule
\endlastfoot
Research area, subarea, domain & Field and topic are kept apart because an NLP benchmark can contain medical or legal items. Datasets are often reused across task communities \citep{koch2021reduced}. Subareas are the categories listed on the paper's arXiv page, which authors choose. Domain means topic only. Definitions of domain vary across NLP studies \citep{ramponi2020neural}, and HELM's domain also covers who wrote the text and when \citep{liang2023helm}. Domain changes are coded at the subtopic level, and 78 of 111 cross a top-level category. & Added after the pilot (Appendix~\ref{app:dev}), so there is no admission case. Examples from the coded data are Strange Stories test $\rightarrow$ ToMBench, psychology $\rightarrow$ CS$^\dagger$, and HolisticBias $\rightarrow$ Cross-Care, identity terms $\rightarrow$ medicine$^\dagger$. \\
Content type & What the instances consist of \citep{gebru2021datasheets}. Structured knowledge rendered as text changes content type and leaves modality unchanged, and so does a change of programming language. & Rad-SpRL $\rightarrow$ RaLEs drops gold annotations from the input$^\dagger$. \\
Linguistic form & Kind of text, such as questions, declarative sentences or dialogue, and surface variety within one language in spelling, wording, syntax and style \citep{bender2018datastatements,wang2021textflint}. A change of language is coded under Language, so translation alone does not change linguistic form. The pilot defined this dimension by spelling, wording and style within one language. The sealed codebook codes kind of text and records such variety in the details of the value, as for FunGLUE. & SuperGLUE $\rightarrow$ FunGLUE adds phonetic misspellings \citep{gupta2023biphone}. \\
Language & A scenario axis in HELM \citep{liang2023helm} and a per-task field in Super-NaturalInstructions \citep{wang2022supernatural}. Programming languages are not natural languages. & GSM8K $\rightarrow$ MGSM by translation \citep{shi2023mgsm}. \\
Modality & The medium that carries the information \citep{baltrusaitis2019multimodal}. Text inside an image remains image input. & WebArena $\rightarrow$ AgentBoard keeps only the accessibility tree of an input that was an accessibility tree, HTML or a screenshot$^\dagger$. \\
Input schema & The fields shown to the model \citep{gebru2021datasheets}. File columns the model never sees do not count, and neither do gold answers. & NQ $\rightarrow$ NQ-Open drops the document \citep{lee2019latent}. \\
Prediction target & What the model must provide, kept apart from which values are allowed and how they are scored. A new answer format alone is not a new target. & SNLI $\rightarrow$ e-SNLI adds explanations \citep{camburu2018esnli}. SQuAD 1.1 $\rightarrow$ 2.0 adds answerability \citep{rajpurkar2018know}. IMDb $\rightarrow$ Sentiment Labelled Sentences moves from review-level to sentence-level sentiment$^\dagger$. \\
Output modality & Translating one modality into another is a core multimodal task \citep{baltrusaitis2019multimodal}. JSON versus plain text is not a modality change. Boxes, masks and action sequences are recorded as output media of their own. & No admission case. There was none in the pilot, and in the coded data all 55 changes across value categories also change the answer space. The dimension is kept because it records the move from visual outputs to text, which the answer space does not name. Of these changes, 41 drop or add boxes or masks. An example is MS COCO $\rightarrow$ MMBench, where boxes become an option letter. \\
Output language & Recorded separately from input language in Super-NaturalInstructions \citep{wang2022supernatural}. It is not implied by input language, since MGSM inputs are multilingual but its answers are numbers. Labels, option letters and numbers are recorded as having no language, so a switch between them and a natural-language answer also counts as a change (Table~\ref{tab:dims}, note d). & SQuAD $\rightarrow$ SQuAD-it turns English answer spans into Italian ones$^\dagger$. \\
Answer space & The type of admissible answers, such as a label set, one lettered option, a number or free text. Selecting items of some classes is subsetting. More options keep the type and are coded as augmentation and robustness of the same \citep{wang2024mmlupro,zheng2024mcq}. The pilot had counted the number of options as an answer-space change. & Breaking NLI $\rightarrow$ CURRICULUM goes from three labels to two \citep{chen2022curriculum}$^\dagger$. \\
Task operation & The action only, such as classify, extract, generate or rank, kept apart from what is acted on. \citet{bean2025measuring} separate the task from the phenomenon it stands for, and Super-NaturalInstructions labels each task with a task type \citep{wang2022supernatural}. The values follow common task-type labels and so partly name the form of the answer, as in multiple-choice selection or span extraction. The most frequent change, classification $\rightarrow$ multiple-choice selection on 17 edges, is of this kind. A rule added during coding reserves agent actions for tool and environment tasks. & XOR-TyDi QA $\rightarrow$ IndicGenBench goes from span extraction to short-answer generation, with target and answer space unchanged$^\dagger$. \\
Interaction structure & Tools, environments and feedback in the loop. Chain of thought is not interaction. & Pilot cases are GSM8K $\rightarrow$ MINT \citep{wang2024mint} and static code tasks $\rightarrow$ InterCode \citep{yang2023intercode}. In the coded data no edge changes interaction structure alone. Of 20 changes, 16 also change the operation, 11 through the agent-actions rule. The closest case is MedQA $\rightarrow$ MediQ, where one turn becomes a dialogue with a simulated patient. Target and answer space stay the same there, and the operation is still multiple-choice selection$^\dagger$. \\
Target construct & Claimed construct versus what is measured \citep{jacobs2021measurement,bean2025measuring}, compared as a relation (\S\ref{sec:codebook}). Options added to every item only to compute a metric, such as ``I don't know'', are ignored when judging robustness of the same. & MMLU $\rightarrow$ MMLU-Pro is robustness of the same (Figure~\ref{fig:example})$^\dagger$. MultiNLI $\rightarrow$ XNLI drops the matched/mismatched design and is narrower$^\dagger$. \\
Metric & How outputs become scores through metrics and decision rules, as surveyed by \citet{gehrmann2023repairing}. The same items under a new metric can change a conclusion. & The pilot case is SQuAD 1.1 $\rightarrow$ 2.0, which adds no-answer scoring \citep{rajpurkar2018know}. From the coded data, GLUECoS $\rightarrow$ MEGAVERSE on the sentiment task moves from F1 to accuracy, with construct, output and task unchanged$^\dagger$. \\
\end{longtable}
}

\section{Edge Fields}
\label{app:fields}

\begin{table}[h]
\centering\scriptsize
\begin{tabular}{@{}>{\raggedright\arraybackslash}p{0.3\linewidth}p{0.66\linewidth}@{}}
\toprule
Field & Content \\
\midrule
source, target & Exact parent and child nodes, after node scoping. \\
source\_type, target\_type & Dataset, benchmark, or benchmark task. \\
source\_paper, target\_paper & Original publication or documentation. \\
source and target research questions & Each study's own research questions, quoted or summarised. \\
target\_context & The child's evaluation contexts, such as zero-shot diagnostic or inoculation. \\
target\_evaluated\_models & Models the child paper actually evaluates. \\
data\_type & Split mapping from source split to target split, each one of train, dev, val, test, original or unknown. \\
lineage\_operations & One or more of the 11 operations. \\
semantic\_change & Preserve, changed or unknown, for the meaning of the full task input. \\
source\_example, target\_example & A verifiable item from each side, ideally the same item. \\
comments & Evidence, coverage, exceptions and paper--data conflicts. \\
lm\_involvement & None, unknown, or the model and its role for each of six steps. \\
verification\_status & Candidate, evidence-supported, row-verified, human-verified. \\
\bottomrule
\end{tabular}
\caption{The 18 coded edge fields, counting each source and target field
separately. Identifier columns are omitted.}
\end{table}

\section{Development History}
\label{app:dev}

\paragraph{Pilot.} A pilot traced five benchmarks up to three steps
upstream, such as Flickr30k $\rightarrow$ SNLI $\rightarrow$ e-SNLI, with a
node table and an edge table of 27 edges. Its first aim was to check that annotators could tell a child
that reuses a parent's data from one that only cites it.

\paragraph{Admission criterion.} The first specification had 16 dimensions
of the benchmark itself. We sought, for each dimension, a published derivation
that changes it while neighbouring dimensions stay fixed, and recorded that case
and its literature basis for each dimension
(Table~\ref{tab:dims} and Appendix~\ref{app:basis}). This is a case-based
form of the requirement that each dimension be distinct from the others
\citep{nickerson2013method}. One witness per dimension shows that the
dimension can vary on its own. It does not show that dimensions are
statistically independent across the coded data (\S\ref{sec:application}).
Three dimensions failed. \emph{Response format} is coded for single
benchmarks by \citet{bean2025measuring}. Along a lineage, a switch between
multiple choice and free text already changes the answer space, and what
remains, such as a number versus JSON, is serialisation. \emph{Prompting
protocol}, such as zero-shot, few-shot or chain of thought, is a setting of
the run, and the codebook records properties of the data.
\emph{Scoring target} could not be coded apart from the metric, so it was
merged into it. This left 13. One survivor, output modality, had no
real-lineage case at the time and was kept provisionally. The coded data
later show it changing on 12.0\% of benchmark-to-benchmark edges. Every
change across value categories also changes the answer space, so it still
has no admission case
(\S\ref{sec:application}). Boundary cases for prediction target, task
operation and target construct, the three most easily confused dimensions,
were written down before coding. In SQuAD 1.1 $\rightarrow$ 2.0,
answerability is a new target, and whether the operation changes depends on
how the task is read. In GSM8K $\rightarrow$ MINT, interaction changes and
the target and operation stay the same. A later rule reserved the
agent-actions operation for tool and environment tasks, so the coded data
record an operation change on this edge as well (Appendix~\ref{app:basis}).

\paragraph{Extensions.} Three research-scope dimensions were then added so
that lineages could be compared across fields, bringing the total back to
16. The target construct became a relation, and the pilot's free-text edge
descriptions became the coded edge fields of \S\ref{sec:codebook}. Later decisions split
translation from reformulation into an operation of its own, replaced
free-text input schemas with fixed field categories, and replaced free-text
subareas with arXiv categories.

\paragraph{Rule log.} Since late October, every rule added during coding carries its date and
an example. Of the 50 comparison rules, 27 predate dated logging. The dated
ones were added in five batches, with 3 on 28 October, 2 on 6 November, 13
on 15 November, 4 on 20 November and 1 on 23 November. Rulings on review
objections were logged
separately as 29 numbered decisions, the last also on 23 November. No rule
was added in the remaining week of
coding, which corresponds to the ending condition of the method in \S\ref{sec:development}. The data were then sealed on 1 December. One later correction, from a late
student review, changed one node value in each of two benchmarks. The 15 November batch came from the
first large review round. We read this as convergence of the rules for these
48 benchmarks. It does not show that the codebook is complete for other
domains.

\section{Human Review}
\label{app:review}

\paragraph{Verdicts.} Two reviewers and a group of students made
51,615 judgements on coded fields. Each judgement marked a field as
correct, needing a minor edit, wrong, or uncertain, and 94.4\% of
judgements were ``correct''. Every benchmark's lineage was reviewed by a
human reviewer. The per-item review records that were kept cover at least
89.6\% of coded fields, or 91.5\% including agent-verified fields. The per-item files of the earliest
reviews were not kept.
Table~\ref{tab:review} breaks the verdicts down by part of the codebook. The
16 categorical dimensions are the most stable, with 4.7\% of node values and
4.0\% of edge comparisons not judged correct. The remaining edge fields are
harder at 9.9\%. These are split, operations, semantic change, LM
involvement and examples. Hardest of all is how the evaluated models were adapted, for
example zero-shot, fine-tuned or transferred, at 29.0\%. This field had the
vaguest definition and received two clarifying rules during coding.

\begin{table}[t]
\centering\small
\begin{tabular}{@{}lrr@{}}
\toprule
Part of the codebook & Judged & Not correct \\
\midrule
\multicolumn{3}{@{}l}{\emph{Node}} \\
\quad 16 dimension values & 16,539 & 4.7\% \\
\quad type, name, year, link, description & 4,715 & 2.6\% \\
\quad paper, research questions, contexts, models & 3,181 & 8.0\% \\
\quad model adaptation & 786 & 29.0\% \\
\multicolumn{3}{@{}l}{\emph{Edge}} \\
\quad 16 dimension comparisons & 15,568 & 4.0\% \\
\quad split, operations, semantic change, LM, examples & 7,200 & 9.9\% \\
\quad whether the edge holds & 992 & 3.3\% \\
\bottomrule
\end{tabular}
\caption{Human review verdicts by part of the codebook, on the 48 sealed
benchmarks. ``Not correct'' covers needs a
minor edit, wrong, and uncertain. Rows for per-part values and the root
checklist are omitted.}
\label{tab:review}
\end{table}

\paragraph{Objections and their outcomes.} For the 2,193 objections with a
recorded decision, 33.0\% were accepted, 34.5\% partly accepted, 9.1\% had
already been fixed, 20.5\% were rejected and 2.6\% were escalated. Rejections
concentrate on edges, at 30.9\% of edge objections against 8.4\% of node
objections. Most arose where a reviewer's judgement of ``changed''
conflicted with an existing comparison rule. Disagreements of this kind
were the main source of new rules.

\paragraph{Signs of automation bias.} Review of AI-drafted codes invites
accepting drafts without checking them, which is known as automation bias. Our evidence on it is
limited. In one early round, two of four errors planted in a
reviewer's pages were caught. Review was therefore more than a pass-through, but the sample
is too small to estimate a miss rate. Three agent spot checks covered 200 accepted
fields in total and found 7 needing minor edits and none wrong, a rate
of 3.5\% with a Wilson 95\% CI of 1.7--7.1\%. These checks were made by
agents, and no second human repeated them.

\paragraph{Agreement between reviewers.} Where two reviewers judged the same
field, they agreed on correct versus not correct for 86.7\% of 1,041 items
judged by a main reviewer and a student, with Cohen's $\kappa=0.14$. Two
students agreed on 87.7\% of 130 items, with $\kappa=0.53$. The low
$\kappa$ reflects that almost all fields were judged correct. These are
agreements on review verdicts, possibly about different versions of a
value. They do not measure independent coding.

\section{Double Coding and Adjudication}
\label{app:irr}

\paragraph{Independent double coding.} To measure reproducibility directly,
two annotators independently re-coded a stratified random sample of 110
edges from the papers alone, without the reviewed codes or AI assistants.
The sample is 10.1\% of the own edges and comes from 41 root benchmarks.
They coded six fields, namely whether the edge holds, train/dev-to-test
reuse, the 11 operations, semantic change, language-model involvement, and
the target-construct relation. The last was coded on the 61 edges whose
source is a benchmark. Following \citet{artstein2008agreement}, we report
percent agreement and Brennan--Prediger $\kappa$ per field
(Table~\ref{tab:irr}). This statistic is
$\kappa_{BP}=(p_o-1/q)/(1-1/q)$ with $q$ allowed values, and skewed labels
do not deflate it. Over the 21 items, which are five single-valued fields,
eleven operations and five language-model steps, mean $\kappa_{BP}$ was 0.88
between the annotators, with 93.3\% agreement. It was 0.81 and 0.82 between
each annotator and the reviewed codes. Agreement was lowest for the
reformulation operation, at 0.60 between the annotators and 0.35 and 0.47
against the reviewed codes. Among single-valued fields it was lowest for
the target-construct relation, at 0.78, 0.64 and 0.60. The two annotators
agreed more with each other than with the reviewed codes. Where both
departed from those codes, the departures show that the drafted and
reviewed codes under-record operations more often than they invent them.
Both annotators added reformulation on 16 of 105 edges, information
extraction on 11 and new annotation on 9. Both annotators had earlier
reviewed the drafted codes for some of these benchmarks, one of them for the
benchmarks of 98 edges and the other for 15. This may inflate their
agreement with those codes.

\paragraph{Sample and protocol.} The 110 edges were drawn at random within strata that keep the population
share of edges entering a root, 44 of the 110, with at most four edges per
benchmark and one per lineage. The annotators saw only the names, types,
years and paper links of the two endpoints, did not discuss items, and first
calibrated on five practice edges. Operations and language-model steps that
the two annotators coded as present fewer than five times in total are left
out of the means.

\paragraph{Adjudication.} The annotators disagreed with each other or with
the reviewed codes on 302 field values across 101 edges. The two
annotators then adjudicated together the 162 values most likely to
need a correction. These were the 149 values on which they agreed with
each other and differed from the reviewed codes, and 13 train/dev-to-test values
on which they disagreed. Rulings followed the codebook and the source papers
or official repositories, and agreement between the annotators did not
settle a value. The rulings kept the reviewed value 72 times and changed it
90 times. They support the reading above. Over all operations, the rulings
upheld 42 of the 53 that both annotators added and 11 of the 31 that both
removed. Additions were upheld for 15 of 16 edges with reformulation, 10 of
11 with information extraction and 8 of 9 with new annotation. Both
annotators coded semantics as preserved on 9 edges that the reviewed codes mark as changed, and
8 of these were recoded as preserved. The 6 train/dev-to-test flags that
both annotators removed were all kept. The other 140 disagreements keep the
reviewed codes. In 123 of them, one annotator agreed with the reviewed code.
The agreement figures above and in
Table~\ref{tab:irr} are computed before adjudication.

\begin{table}[h]
\centering\small
\begin{tabular}{@{}lrrrrrr@{}}
\toprule
 & & & \multicolumn{2}{c}{A vs.\ B} & A vs.\ rev. & B vs.\ rev. \\
Field & $q$ & $n$ & agr.\,\% & $\kappa_{BP}$ & $\kappa_{BP}$ & $\kappa_{BP}$ \\
\midrule
Edge holds & 3 & 110 & 95.5 & 0.93 & 0.93 & 1.00 \\
Train/dev $\to$ test & 3 & 105 & 87.6 & 0.81 & 0.66 & 0.76 \\
Operations, mean of 11 & 2 & 105 & 92.9 & 0.86 & 0.78 & 0.78 \\
Operation set, exact match & -- & 105 & 54.3 & -- & -- & -- \\
Semantic change & 3 & 105 & 92.4 & 0.89 & 0.73 & 0.74 \\
LM involvement & 3 & 105 & 94.3 & 0.91 & 0.76 & 0.74 \\
LM steps, mean of 5 & 2 & 105 & 97.5 & 0.95 & 0.93 & 0.93 \\
Target construct & 7 & 58 & 81.0 & 0.78 & 0.64 & 0.60 \\
\midrule
Mean over 21 items & & & 93.3 & 0.88 & 0.81 & 0.82 \\
\bottomrule
\end{tabular}
\caption{Independent double coding of 110 sampled edges. A and B are the
two annotators, rev.\ means the reviewed codes, and $q$ is the number of
allowed values. $n$ counts edges both annotators coded as holding, and for
the target construct only those with a benchmark source. B coded every edge
as holding, so B vs.\ rev.\ uses 110 edges, or 61 for the target construct.
The step ``simulation'' has fewer than five positives and is left out of the
step mean. All figures are computed on the codes before adjudication.}
\label{tab:irr}
\end{table}

\end{document}